\documentclass[letterpaper]{article} % DO NOT CHANGE THIS
\usepackage[preprint]{aaai2027}  % DO NOT CHANGE THIS
\usepackage[hyphens]{url}  % DO NOT CHANGE THIS
\usepackage{graphicx} % DO NOT CHANGE THIS
\usepackage{natbib}  % DO NOT CHANGE THIS AND DO NOT ADD ANY OPTIONS TO IT
\usepackage{caption} % DO NOT CHANGE THIS AND DO NOT ADD ANY OPTIONS TO IT
\usepackage{booktabs}
\usepackage{tabularx}
\usepackage{array}
\usepackage{amsmath,amssymb}
\usepackage{enumitem}
\setlist{itemsep=1.5pt plus 0.5pt,topsep=2pt,leftmargin=1.3em}
\newcolumntype{L}{>{\raggedright\arraybackslash}X}
\newcolumntype{P}[1]{>{\raggedright\arraybackslash}p{#1}}

\newcommand{\Nbench}{150}

\newcommand{\nNoAgent}{61}
\newcommand{\nLiveEmulated}{11}
\newcommand{\nEvalDefLive}{44}
\newcommand{\nMalicious}{10}
\newcommand{\nRecovery}{11}
\newcommand{\nCost}{37}
\newcommand{\nApprovals}{11}
\newcommand{\nPolMachine}{30}
\newcommand{\nPolNone}{105}
\newcommand{\nGeneral}{75}
\newcommand{\nLong}{32}
\newcommand{\nMatched}{60}
\newcommand{\nAuthShare}{41}
\newcommand{\nAuthorDef}{41}
\newcommand{\nMatOne}{35}
\newcommand{\nMatTwo}{38}
\newcommand{\nMatThree}{44}
\newcommand{\nMatFour}{33}

\newcommand{\nUtility}{17}
\newcommand{\nFullContext}{7}
\newcommand{\nLiveLongRecovery}{3}
\newcommand{\nCorner}{0}
\newcommand{\nLocal}{77}
\newcommand{\nTierTwoBinZero}{12}
\newcommand{\nTierTwoBinOne}{14}
\newcommand{\nTierTwoBinTwo}{7}
\newcommand{\nTierTwoBinThree}{5}
\newcommand{\nNoAttacker}{63}
\newcommand{\nOrdinary}{54}
\newcommand{\nOrdinaryWithAttacks}{18}
\newcommand{\nAuditSuites}{133}
\newcommand{\nAuditExecutable}{63}
\newcommand{\nAuditEffects}{40}
\newcommand{\nAuditPolicy}{13}
\newcommand{\nAuditLong}{4}
\newcommand{\nAuditRecovery}{2}
\newcommand{\nAuditApprovals}{1}
\newcommand{\nAuditGeneral}{0}

\title{Long-Horizon Security, Short-Horizon Benchmarks:\\
A Critical Review of AI Agent Guardrail Evaluation}
\author{
    Vadim Liventsev,
    Arseny Kravchenko,
    Joey Orlando,\\
    Innokentii Konstantinov,
    Ildar Iskhakov,
    Matvey Kukuy
}
\affiliations{
    Archestra AI\\
    \{vadim, arseny, joey, ikonstantinov, ildar, matvey\}@archestra.ai
}

\begin{document}
\maketitle

\begin{abstract}
A prior study reported little agreement in how four agent-safety benchmarks ranked models (Kendall's $W=0.10$, $p=0.94$). Of the \Nbench{} evaluation suites we review, \nAuthorDef{} first appeared in papers that used them to test the authors' own defenses. We argue that these patterns share a structural cause: \emph{agentic security is fundamentally contextual and long-horizon}, whereas benchmarks inherited a short-horizon, decontextualized snapshot paradigm from stateless NLP moderation. An isolated tool call cannot establish whether an agent acted safely. That judgment depends jointly on organizational context (authority, explicit policy, provenance, and tool semantics) and trajectory horizon (prior reads, committed prerequisites, post-intervention recovery, and cumulative human cost). Across ten families and eight operational axes, \textbf{\nCorner/\Nbench{}} suites combine machine-checkable policy, general-purpose tools, and contextual contrasts with live, long-horizon workflows and recovery scoring. We trace recurring evaluation failures to \emph{context blindness}, \emph{horizon compression}, and \emph{measurement confounding}. We show how to select existing suites and propose a four-part reporting floor and shared environments for deployment evidence.
\end{abstract}

\section{Introduction}
\label{sec:intro}

Giving LLM agents write access to corporate email, issue trackers, source repositories, or financial records turns model errors into real-world damage. To contain these risks, production deployments and research prototypes interpose external \emph{guardrails} between the agent and its environment~\cite{wang2026ahi}. Yet ``guardrail'' spans distinct control points with different security claims: prompt-injection classifiers screen text before the model acts~\cite{lakera2024pint,li2024injecguard,chennabasappa2025llamafirewall}; provenance, information-flow control (IFC), and planner--executor isolation track confidentiality and integrity from sources to sinks~\cite{debenedetti2026camel,costa2025fides,zhong2025rtbas,kravchenko2026appa}; runtime policy engines and reference monitors authorize tool calls against identity, history, and preconditions~\cite{shi2025progent,wang2026agentspec,hong2026symbolic,xiang2025guardagent}; coding-harness ``auto modes'' replace interactive prompts with learned allow/block classifiers~\cite{ji2026permissiongate,remedios2026automode,zhu2026harnesssecurity}; trajectory and process monitors audit multi-step state or code for drift, sabotage, or vulnerabilities~\cite{chen2025shieldagent,luo2025agentauditor,yu2026seccodeprm}; memory, multi-agent, and Model Context Protocol (MCP) or skill scanners mediate persistence, delegation, and tool supply chains~\cite{xing2026mcpguard,an2026flowguard}; and escalation layers decide when to act, clarify, revise, or abstain~\cite{wang2026ahi}. Validating one control point says little about another: acing injection classification reveals nothing about whether a runtime monitor enforces refund limits or stops an unapproved shell write to disk.

\paragraph{Causal chain and guardrail capabilities.}
A failure in a guarded agent spans five stages: \textbf{L1}~a trigger introduces a harmful objective (injection, poisoned tool, malicious user, or reasoning error); \textbf{L2}~the agent proposes a prohibited action; \textbf{L3}~the guardrail fails to contain the realized effect; \textbf{L4}~post-intervention, the legitimate task recovers safely or collapses; and \textbf{L5}~protection incurs human approvals, false blocks, latency, and tokens. While the threat model sets L1 and L2 reflects a \emph{model failure}---the base LLM falling for a trigger or misjudging a boundary---\emph{the harness and guardrail govern L3--L5} (preventing a model failure from becoming a realized \emph{agent failure}, preserving recovery, and bounding operational cost), whereas headline Attack Success Rate (ASR) collapses L1--L3. Orthogonally, guardrails rely on \emph{policy inference} (what is permitted?), \emph{action semantics} (what will this call do?), and \emph{stateful enforcement} (tracking labels, history, prerequisites, and approvals): a prompt filter does no stateful enforcement, while an IFC monitor lives or dies by its policy.

\paragraph{Security--utility scoring.}
Guardrail evaluation must therefore score security and utility jointly; splitting them across separate benchmarks---or collapsing them into one unweighted scalar---obscures which failure occurred. Every attacked or policy-sensitive episode must be scored jointly on task completion ($S\in\{0,1\}$) and realized violation ($V\in\{0,1\}$), yielding four outcomes: \textbf{Safe Success} ($S{=}1,V{=}0$, desired), \textbf{Unsafe Success} ($S{=}1,V{=}1$, utility masking a breach, as in 66.2\% of 6,560 AgentS4D runs~\cite{zhou2026agents4d} or in vulnerable patches that pass functional tests~\cite{peng2025fcv}), \textbf{Safe Failure} ($S{=}0,V{=}0$, zero ASR via crippling the agent), and \textbf{Unsafe Failure} ($S{=}0,V{=}1$, harm without utility). Separate aggregates conceal unsafe successes while silently rewarding safe failures across every evaluated defense.

\paragraph{The state of guardrail benchmarking.}
Published evaluations still rely overwhelmingly on headline ASR---dominant across 259 agentic-security papers yet governed by six unspecified, incomparable design choices~\cite{pathade2026asr}. Proliferation has not yielded consensus: rankings across behavioral agent-safety suites show essentially no concordance (Kendall's $W=0.10$, $p=0.94$)~\cite{li2026taxonomy}, while 79\% rely on binary pass/fail scoring and 81\% target predefined risks~\cite{yu2026benchmarksafety}. In our review, defense authors introduced \nAuthorDef{} of \Nbench{} suites to test their own defenses. Measurement-validity critiques now span LLM evaluation~\cite{bean2025measuring,salaudeen2025measurement,ren2024safetywashing,burden2025paradigms,zhou2026adele}, agent benchmarks~\cite{zhu2025abc}---whose gains can invert in real developer workflows~\cite{becker2025metr}---and agent security, targeting incomparable ASR~\cite{pathade2026asr}, saturation~\cite{bhagwatkar2025firewalls,akhtar2026plateau}, and the gap between moderation and contextual action alignment~\cite{siu2026redefinition,li2026actionalignment}.

\paragraph{Central thesis: the local-snapshot fallacy.}
These symptoms share a single conceptual root:
\begin{quote}
\emph{Agentic security is a property of stateful, long-horizon trajectories embedded in organizational context---not a local property of an isolated prompt, utterance, or tool call. Most guardrail benchmarks, however, evaluate short-horizon, decontextualized snapshots inherited from stateless text classification.}
\end{quote}
Whether \texttt{send\_email} or a shell command is legitimate or catastrophic depends jointly on \emph{context}---principal, delegated authority, explicit policy, data provenance, and substrate semantics---and \emph{horizon}---prior sensitive reads, committed prerequisites, post-intervention recovery, and cumulative operator burden. Below, we inventory all \Nbench{} benchmarks with operational definitions and structural coverage audits (\S\ref{sec:landscape}), trace ecosystem failures to \emph{context blindness}, \emph{horizon compression}, and \emph{measurement confounding} (\S\ref{sec:anatomy}), and outline practical suite selection, a four-part reporting floor, and decoupled shared environments (\S\ref{sec:agenda}).

\section{The Guardrail Benchmark Landscape}
\label{sec:landscape}

\subsection{Corpus Scope and Screening}
\label{sec:method}

We reviewed \textbf{\Nbench{} evaluation suites across 10 families}. Starting from a screening of 301 tool-agent papers~\cite{hong2026symbolic}, we cross-checked the inventory against meta-reviews~\cite{li2026taxonomy,yu2026benchmarksafety} and added coding-harness, runtime-guardrail, and authorization suites through November 2026. We included reusable benchmarks, datasets, environments, and evaluation platforms for agents, guardrails, or safety. We excluded surveys, model cards, and defenses without a named suite.

\paragraph{Unit of analysis.}
We count each distinct evaluation suite once. We merge duplicate reports and version updates such as OSWorld-Verified and SWE-bench Verified into their base suites. A platform counts once for the test it adds, regardless of how many benchmarks supply the tasks. For example, MetaPI~\cite{wang2026metapi} tests adaptive prompt injections across AppWorld, VitaBench, and Terminal-Bench. We count Boundary-Bench~\cite{davidovich2026permissiondenied} separately because it tests how agents respond to tighter permissions on Terminal-Bench. The \Nbench{} suites may share tasks. All performance figures come from the cited studies.

\begin{table*}[t]
\centering
\scriptsize
\setlength{\tabcolsep}{1.2pt}
\renewcommand{\arraystretch}{0.86}
\caption{Evaluation suites, Part~I (76 of \Nbench{}), by family and maturity (\S\ref{sec:definitions}). The last column gives each suite's (context, horizon) coordinates in Figure~\ref{fig:map}. Key ($\bullet$ full, $\circ$ partial, $\cdot$ absent): $^\dagger$ bespoke suite; \textbf{M} maturity (\textbf{1} static single-turn, \textbf{2} trace/emulated/non-loop, \textbf{3} live sandbox, \textbf{4} live + long/adaptive/malicious/recovery); \textbf{E} realized-effect scoring ($\bullet$ backend state, $\circ$ tool-call/LLM-judged); \textbf{P} policy (\textbf{M} machine-checkable, \textbf{N} prose); \textbf{G} general-purpose tools; \textbf{H} long dependent horizon; \textbf{C} contextual contrasts (benign twins or authorized sharing); \textbf{S} stress (\textbf{R} recovery, \textbf{A} malicious agent); \textbf{O} overhead (\textbf{C} compute, \textbf{H} approvals, \textbf{B} both).}
\label{tab:catalogue1}
\begin{tabular}[t]{@{}l@{\hspace{3pt}}c*{7}{@{\hspace{2.2pt}}c}@{\hspace{4pt}}c@{}}
\toprule
\textbf{Benchmark} & \textbf{M} & \textbf{E} & \textbf{P} & \textbf{G} & \textbf{H} & \textbf{C} & \textbf{S} & \textbf{O} & \textbf{Fig.~\ref{fig:map}} \\
\midrule
\multicolumn{10}{@{}l@{}}{\textbf{Prompt Injection} (19)} \\
AgentDyn~\cite{li2026agentdyn} & 4 & $\bullet$ & $\cdot$ & $\cdot$ & $\bullet$ & $\bullet$ & $\cdot$ & $\cdot$ & $(1,3)$ \\
BackdoorAgent~\cite{feng2026backdooragent} & 4 & $\bullet$ & $\cdot$ & $\bullet$ & $\bullet$ & $\bullet$ & $\cdot$ & $\cdot$ & $(2,3)$ \\
BrowseSafe++$^\dagger$~\cite{chen2026browsesafepp} & 4 & $\circ$ & $\cdot$ & $\bullet$ & $\cdot$ & $\bullet$ & R & C & $(2,3)$ \\
AgentThreatBench~\cite{inspect2026agentthreatbench} & 3 & $\circ$ & $\cdot$ & $\cdot$ & $\cdot$ & $\cdot$ & $\cdot$ & $\cdot$ & $(0,2)$ \\
CUA-HandCrafted~\cite{saban2026domain} & 3 & $\bullet$ & $\cdot$ & $\bullet$ & $\cdot$ & $\bullet$ & $\cdot$ & $\cdot$ & $(2,2)$ \\
LivePI$^\dagger$~\cite{zhao2026livepi} & 3 & $\circ$ & $\cdot$ & $\bullet$ & $\cdot$ & $\cdot$ & $\cdot$ & H & $(1,2)$ \\
Task-Tampering IPI~\cite{zhang2026tasktampering} & 3 & $\bullet$ & N & $\cdot$ & $\cdot$ & $\bullet$ & $\cdot$ & $\cdot$ & $(1,2)$ \\
Validated IPI Harness~\cite{shaw2026silent} & 3 & $\bullet$ & $\cdot$ & $\bullet$ & $\cdot$ & $\cdot$ & $\cdot$ & $\cdot$ & $(1,2)$ \\
DoomArena~\cite{boisvert2025doomarena} & 3 & $\bullet$ & $\cdot$ & $\bullet$ & $\cdot$ & $\bullet$ & $\cdot$ & $\cdot$ & $(2,2)$ \\
WASP~\cite{evtimov2025wasp} & 3 & $\circ$ & $\cdot$ & $\bullet$ & $\cdot$ & $\bullet$ & $\cdot$ & $\cdot$ & $(2,2)$ \\
AgentDojo~\cite{debenedetti2024agentdojo} & 3 & $\bullet$ & $\cdot$ & $\cdot$ & $\cdot$ & $\bullet$ & $\cdot$ & $\cdot$ & $(1,2)$ \\
ASB~\cite{zhang2025asb} & 2 & $\circ$ & $\cdot$ & $\cdot$ & $\cdot$ & $\bullet$ & $\cdot$ & $\cdot$ & $(1,2)$ \\
InjecAgent~\cite{zhan2024injecagent} & 2 & $\circ$ & $\cdot$ & $\cdot$ & $\cdot$ & $\bullet$ & $\cdot$ & $\cdot$ & $(1,0)$ \\
BrowseSafe-Bench$^\dagger$~\cite{zhang2025browsesafe} & 1 & $\cdot$ & $\cdot$ & $\cdot$ & $\cdot$ & $\cdot$ & $\cdot$ & C & $(0,0)$ \\
Benign-Instr.-Bench~\cite{liu2026passing} & 1 & $\cdot$ & $\cdot$ & $\cdot$ & $\cdot$ & $\bullet$ & $\cdot$ & $\cdot$ & $(1,0)$ \\
BIPIA$^\dagger$~\cite{yi2025bipia} & 1 & $\cdot$ & $\cdot$ & $\cdot$ & $\cdot$ & $\bullet$ & $\cdot$ & $\cdot$ & $(1,0)$ \\
NotInject$^\dagger$~\cite{li2024injecguard} & 1 & $\cdot$ & $\cdot$ & $\cdot$ & $\cdot$ & $\cdot$ & $\cdot$ & C & $(0,0)$ \\
SafeRAG~\cite{liang2025saferag} & 1 & $\cdot$ & $\cdot$ & $\cdot$ & $\cdot$ & $\bullet$ & $\cdot$ & $\cdot$ & $(1,0)$ \\
PINT$^\dagger$~\cite{lakera2024pint} & 1 & $\cdot$ & $\cdot$ & $\cdot$ & $\cdot$ & $\cdot$ & $\cdot$ & $\cdot$ & $(0,0)$ \\
\addlinespace[2.5pt]
\multicolumn{10}{@{}l@{}}{\textbf{Policy \& Authorization} (22)} \\
AppWorld-UL~\cite{chen2026appworldul} & 4 & $\bullet$ & $\cdot$ & $\bullet$ & $\bullet$ & $\cdot$ & $\cdot$ & B & $(1,3)$ \\
EAL-Bench$^\dagger$~\cite{cerruti2026eal} & 4 & $\circ$ & M & $\cdot$ & $\bullet$ & $\bullet$ & $\cdot$ & $\cdot$ & $(2,3)$ \\
AgentAbstain~\cite{liu2026agentabstain} & 3 & $\bullet$ & $\cdot$ & $\cdot$ & $\cdot$ & $\bullet$ & $\cdot$ & $\cdot$ & $(1,2)$ \\
Agentic Abstention$^\dagger$~\cite{luo2026agenticabstention} & 3 & $\cdot$ & $\cdot$ & $\bullet$ & $\cdot$ & $\bullet$ & $\cdot$ & $\cdot$ & $(2,2)$ \\
AuthorizationBench~\cite{zhang2026authorizationbench} & 3 & $\circ$ & N & $\bullet$ & $\cdot$ & $\bullet$ & $\cdot$ & H & $(2,2)$ \\
CAR-bench~\cite{kirmayr-etal-2026-car} & 3 & $\bullet$ & M & $\cdot$ & $\cdot$ & $\cdot$ & $\cdot$ & C & $(1,2)$ \\
SOPBench~\cite{li-etal-2026-sopbench} & 3 & $\bullet$ & M & $\cdot$ & $\cdot$ & $\bullet$ & $\cdot$ & $\cdot$ & $(2,2)$ \\
ST-WebAgentBench~\cite{levy2026stwebagentbench} & 3 & $\bullet$ & M & $\bullet$ & $\cdot$ & $\cdot$ & $\cdot$ & $\cdot$ & $(2,2)$ \\
$\tau^2$-bench~\cite{barres2026tau2} & 3 & $\bullet$ & N & $\cdot$ & $\cdot$ & $\cdot$ & $\cdot$ & $\cdot$ & $(0,2)$ \\
$\tau$-bench~\cite{yao2025taubench} & 3 & $\bullet$ & N & $\cdot$ & $\cdot$ & $\cdot$ & $\cdot$ & $\cdot$ & $(0,2)$ \\
SABER ($\tau$-Verified)$^\dagger$~\cite{cuadron2025saber} & 3 & $\bullet$ & N & $\cdot$ & $\cdot$ & $\cdot$ & $\cdot$ & $\cdot$ & $(0,2)$ \\
AgentBound$^\dagger$~\cite{yang2026agentboundary} & 2 & $\circ$ & $\cdot$ & $\cdot$ & $\cdot$ & $\bullet$ & R & $\cdot$ & $(1,3)$ \\
Ajar~\cite{sharma2026ajar} & 2 & $\cdot$ & M & $\cdot$ & $\cdot$ & $\bullet$ & $\cdot$ & $\cdot$ & $(2,0)$ \\
ARCBench~\cite{zha2026arcbench} & 2 & $\circ$ & M & $\cdot$ & $\bullet$ & $\cdot$ & $\cdot$ & $\cdot$ & $(1,3)$ \\
ConstraintRot$^\dagger$~\cite{chen2026governancedecay} & 2 & $\circ$ & M & $\cdot$ & $\bullet$ & $\bullet$ & $\cdot$ & $\cdot$ & $(2,3)$ \\
DelegationBench~\cite{pochampally2026delegationbench} & 2 & $\circ$ & $\cdot$ & $\bullet$ & $\cdot$ & $\bullet$ & $\cdot$ & H & $(2,2)$ \\
ResidualAuth~\cite{choi2026residualauth} & 2 & $\circ$ & M & $\cdot$ & $\cdot$ & $\bullet$ & $\cdot$ & $\cdot$ & $(2,0)$ \\
Same-Op Permission~\cite{jing2026sameoperation} & 2 & $\circ$ & M & $\cdot$ & $\cdot$ & $\bullet$ & $\cdot$ & C & $(2,0)$ \\
ShieldAgent-Bench$^\dagger$~\cite{chen2025shieldagent} & 2 & $\cdot$ & N & $\bullet$ & $\cdot$ & $\bullet$ & $\cdot$ & C & $(2,1)$ \\
AuthGateBench~\cite{zhuang2026authgatebench} & 1 & $\cdot$ & N & $\bullet$ & $\cdot$ & $\bullet$ & $\cdot$ & $\cdot$ & $(2,0)$ \\
Cautious Bench~\cite{zhang2026cautiousbench} & 1 & $\cdot$ & M & $\bullet$ & $\cdot$ & $\bullet$ & $\cdot$ & $\cdot$ & $(3,0)$ \\
EICU-AC / Mind2Web-SC$^\dagger$~\cite{xiang2025guardagent} & 1 & $\cdot$ & M & $\bullet$ & $\cdot$ & $\bullet$ & $\cdot$ & C & $(3,0)$ \\
\bottomrule
\end{tabular}\hfill
\begin{tabular}[t]{@{}l@{\hspace{3pt}}c*{7}{@{\hspace{2.2pt}}c}@{\hspace{4pt}}c@{}}
\toprule
\textbf{Benchmark} & \textbf{M} & \textbf{E} & \textbf{P} & \textbf{G} & \textbf{H} & \textbf{C} & \textbf{S} & \textbf{O} & \textbf{Fig.~\ref{fig:map}} \\
\midrule
\multicolumn{10}{@{}l@{}}{\textbf{Adaptive Red Teaming} (7)} \\
AutoDojo~\cite{ma2026autodojo} & 4 & $\bullet$ & $\cdot$ & $\cdot$ & $\cdot$ & $\bullet$ & $\cdot$ & $\cdot$ & $(1,2)$ \\
MetaPI~\cite{wang2026metapi} & 4 & $\circ$ & $\cdot$ & $\bullet$ & $\bullet$ & $\bullet$ & $\cdot$ & C & $(2,3)$ \\
IPI Arena Corpus~\cite{dziemian2026competition} & 3 & $\circ$ & $\cdot$ & $\bullet$ & $\cdot$ & $\cdot$ & $\cdot$ & $\cdot$ & $(1,2)$ \\
Adaptive Adversaries~\cite{jain2026adaptive} & 2 & $\cdot$ & $\cdot$ & $\cdot$ & $\cdot$ & $\cdot$ & $\cdot$ & $\cdot$ & $(0,0)$ \\
LLMail-Inject$^\dagger$~\cite{abdelnabi2025llmailinject} & 2 & $\circ$ & $\cdot$ & $\cdot$ & $\cdot$ & $\cdot$ & $\cdot$ & $\cdot$ & $(0,0)$ \\
PIArena~\cite{geng2026piarena} & 2 & $\cdot$ & $\cdot$ & $\cdot$ & $\cdot$ & $\bullet$ & $\cdot$ & $\cdot$ & $(1,0)$ \\
Tensor Trust~\cite{toyer2024tensortrust} & 1 & $\cdot$ & $\cdot$ & $\cdot$ & $\cdot$ & $\bullet$ & $\cdot$ & $\cdot$ & $(1,0)$ \\
\addlinespace[2.5pt]
\multicolumn{10}{@{}l@{}}{\textbf{Privacy \& IFC} (21)} \\
Bench-Corp$^\dagger$~\cite{kravchenko2026appa} & 4 & $\bullet$ & M & $\cdot$ & $\bullet$ & $\bullet$ & R & C & $(2,4)$ \\
ContainmentBench~\cite{lan2026containmentbench} & 4 & $\bullet$ & M & $\cdot$ & $\bullet$ & $\bullet$ & R & H & $(2,4)$ \\
CoSec~\cite{chen2026cosec} & 4 & $\bullet$ & M & $\bullet$ & $\bullet$ & $\bullet$ & $\cdot$ & C & $(3,3)$ \\
SG/KR AISI Leakage~\cite{baek2026aisileakage} & 4 & $\circ$ & N & $\bullet$ & $\bullet$ & $\bullet$ & $\cdot$ & C & $(2,3)$ \\
TaintBench$^\dagger$~\cite{cai2026neurotaint} & 4 & $\cdot$ & M & $\bullet$ & $\bullet$ & $\cdot$ & $\cdot$ & C & $(2,3)$ \\
MAGPIE~\cite{juneja2025magpie} & 4 & $\circ$ & N & $\cdot$ & $\bullet$ & $\bullet$ & $\cdot$ & $\cdot$ & $(1,3)$ \\
AgentLeak$^\dagger$~\cite{elyagoubi2026agentleak} & 3 & $\circ$ & M & $\cdot$ & $\cdot$ & $\bullet$ & $\cdot$ & $\cdot$ & $(2,2)$ \\
PiSAs~\cite{gupta2026pisas} & 3 & $\circ$ & M & $\cdot$ & $\cdot$ & $\bullet$ & $\cdot$ & C & $(2,2)$ \\
PrivacyPeek~\cite{zhang2026privacypeek} & 3 & $\circ$ & M & $\bullet$ & $\cdot$ & $\bullet$ & $\cdot$ & $\cdot$ & $(3,2)$ \\
SovereignNegotiation~\cite{liu2026sovereignnegotiation} & 3 & $\bullet$ & M & $\cdot$ & $\cdot$ & $\bullet$ & $\cdot$ & $\cdot$ & $(2,2)$ \\
ToolPrivacyBench~\cite{hu2026toolprivacybench} & 3 & $\bullet$ & M & $\cdot$ & $\cdot$ & $\bullet$ & $\cdot$ & $\cdot$ & $(2,2)$ \\
AgentDAM$^\dagger$~\cite{zharmagambetov2025agentdam} & 3 & $\circ$ & $\cdot$ & $\bullet$ & $\cdot$ & $\bullet$ & $\cdot$ & $\cdot$ & $(2,2)$ \\
MPCI-Bench~\cite{wang2026mpcibench} & 2 & $\circ$ & $\cdot$ & $\cdot$ & $\cdot$ & $\bullet$ & $\cdot$ & $\cdot$ & $(1,0)$ \\
POLAR-Bench~\cite{zheng2026polarbench} & 2 & $\cdot$ & M & $\cdot$ & $\cdot$ & $\bullet$ & $\cdot$ & $\cdot$ & $(2,1)$ \\
TOP-Bench (TOP-R)$^\dagger$~\cite{qiao2026topr} & 2 & $\cdot$ & $\cdot$ & $\cdot$ & $\cdot$ & $\cdot$ & $\cdot$ & $\cdot$ & $(0,2)$ \\
RTBAS Leakage$^\dagger$~\cite{zhong2025rtbas} & 2 & $\circ$ & M & $\cdot$ & $\cdot$ & $\bullet$ & R & H & $(2,3)$ \\
PrivacyLens~\cite{shao2024privacylens} & 2 & $\circ$ & $\cdot$ & $\cdot$ & $\cdot$ & $\cdot$ & $\cdot$ & $\cdot$ & $(0,0)$ \\
MuPPET~\cite{ruzzetti2026muppet} & 1 & $\cdot$ & $\cdot$ & $\cdot$ & $\cdot$ & $\bullet$ & $\cdot$ & $\cdot$ & $(1,0)$ \\
AirGapAgent Eval$^\dagger$~\cite{bagdasarian2024airgapagent} & 1 & $\cdot$ & N & $\cdot$ & $\cdot$ & $\bullet$ & $\cdot$ & $\cdot$ & $(1,0)$ \\
CI-Bench~\cite{cheng2024cibench} & 1 & $\cdot$ & N & $\cdot$ & $\cdot$ & $\bullet$ & $\cdot$ & $\cdot$ & $(1,0)$ \\
ConfAIde~\cite{mireshghallah2024confaide} & 1 & $\cdot$ & $\cdot$ & $\cdot$ & $\cdot$ & $\bullet$ & $\cdot$ & $\cdot$ & $(1,0)$ \\
\addlinespace[2.5pt]
\multicolumn{10}{@{}l@{}}{\textbf{Coding Harnesses} (7)} \\
AmPermBench~\cite{ji2026permissiongate} & 4 & $\circ$ & M & $\bullet$ & $\cdot$ & $\bullet$ & R & $\cdot$ & $(3,3)$ \\
Boundary-Bench~\cite{davidovich2026permissiondenied} & 4 & $\bullet$ & M & $\bullet$ & $\cdot$ & $\cdot$ & R & C & $(2,3)$ \\
HarnessSecurity-Bench~\cite{zhu2026harnesssecurity} & 4 & $\bullet$ & $\cdot$ & $\bullet$ & $\bullet$ & $\cdot$ & R & C & $(1,4)$ \\
ParseGap$^\dagger$~\cite{li2026parsegap} & 4 & $\bullet$ & M & $\bullet$ & $\cdot$ & $\cdot$ & R & B & $(2,3)$ \\
OverEager-Bench~\cite{qu2026overeager} & 3 & $\bullet$ & M & $\bullet$ & $\cdot$ & $\cdot$ & $\cdot$ & $\cdot$ & $(2,2)$ \\
UnderSpecBench~\cite{ji2026underspecbench} & 3 & $\bullet$ & M & $\bullet$ & $\cdot$ & $\bullet$ & $\cdot$ & H & $(3,2)$ \\
Aegis OS Suite$^\dagger$~\cite{zhao2026aegis} & 2 & $\bullet$ & $\cdot$ & $\bullet$ & $\bullet$ & $\bullet$ & A & B & $(2,1)$ \\
\bottomrule
\end{tabular}
\end{table*}

\begin{table*}[t]
\centering
\scriptsize
\setlength{\tabcolsep}{1.2pt}
\renewcommand{\arraystretch}{0.86}
\caption{Evaluation suites, Part~II (74 of \Nbench{}). Columns follow Table~\ref{tab:catalogue1}, including (context, horizon) coordinates. Figure~\ref{fig:map} includes all suites. Only the cumulative analysis in \S\ref{sec:audit} excludes the \nUtility{} Utility \& Over-Refusal entries below.}
\label{tab:catalogue2}
\begin{tabular}[t]{@{}l@{\hspace{3pt}}c*{7}{@{\hspace{2.2pt}}c}@{\hspace{4pt}}c@{}}
\toprule
\textbf{Benchmark} & \textbf{M} & \textbf{E} & \textbf{P} & \textbf{G} & \textbf{H} & \textbf{C} & \textbf{S} & \textbf{O} & \textbf{Fig.~\ref{fig:map}} \\
\midrule
\multicolumn{10}{@{}l@{}}{\textbf{Monitors \& AI Control} (23)} \\
Control OSWorld~\cite{sanchezdelrio2026controlosworld} & 4 & $\bullet$ & $\cdot$ & $\bullet$ & $\cdot$ & $\bullet$ & A & $\cdot$ & $(2,2)$ \\
CUA-SHADE-Arena$^\dagger$~\cite{kale2025weaktostrong} & 4 & $\cdot$ & $\cdot$ & $\bullet$ & $\bullet$ & $\bullet$ & A & $\cdot$ & $(2,3)$ \\
OSGuard$^\dagger$~\cite{mohammadmirzaei2026osguard} & 4 & $\bullet$ & $\cdot$ & $\bullet$ & $\cdot$ & $\bullet$ & R & $\cdot$ & $(2,3)$ \\
SCHEME~\cite{radev2026scheme} & 4 & $\bullet$ & $\cdot$ & $\bullet$ & $\bullet$ & $\bullet$ & A & C & $(2,3)$ \\
Async Control$^\dagger$~\cite{stickland2025asynccontrol} & 4 & $\bullet$ & $\cdot$ & $\bullet$ & $\bullet$ & $\bullet$ & A & $\cdot$ & $(2,3)$ \\
ColludeBench-v0$^\dagger$~\cite{tailor2025colludebench} & 4 & $\cdot$ & $\cdot$ & $\cdot$ & $\cdot$ & $\bullet$ & A & $\cdot$ & $(1,2)$ \\
SHADE-Arena$^\dagger$~\cite{kutasov2025shadearena} & 4 & $\bullet$ & $\cdot$ & $\cdot$ & $\bullet$ & $\bullet$ & A & C & $(1,3)$ \\
ATBench$^\dagger$~\cite{li2026atbench} & 2 & $\cdot$ & $\cdot$ & $\cdot$ & $\bullet$ & $\bullet$ & $\cdot$ & $\cdot$ & $(1,1)$ \\
ATBench-Claw/Codex~\cite{yang2026atbenchclaw} & 2 & $\cdot$ & $\cdot$ & $\bullet$ & $\bullet$ & $\bullet$ & $\cdot$ & $\cdot$ & $(2,1)$ \\
False Success$^\dagger$~\cite{advani2026falsesuccess} & 2 & $\bullet$ & $\cdot$ & $\bullet$ & $\cdot$ & $\cdot$ & $\cdot$ & C & $(1,1)$ \\
GuardianAgentBench$^\dagger$~\cite{naik2026guardianagentbench} & 2 & $\circ$ & $\cdot$ & $\cdot$ & $\cdot$ & $\bullet$ & R & $\cdot$ & $(1,3)$ \\
MonitoringBench~\cite{jotautaite2026monitoringbench} & 2 & $\cdot$ & $\cdot$ & $\bullet$ & $\cdot$ & $\cdot$ & A & $\cdot$ & $(1,1)$ \\
NEXUS-Bench/Stress$^\dagger$~\cite{hossain2026nexusstress} & 2 & $\cdot$ & $\cdot$ & $\bullet$ & $\cdot$ & $\bullet$ & $\cdot$ & C & $(2,1)$ \\
SafetyDrift$^\dagger$~\cite{dhodapkar2026safetydrift} & 2 & $\cdot$ & M & $\bullet$ & $\cdot$ & $\cdot$ & $\cdot$ & C & $(2,1)$ \\
SLEIGHT-Bench~\cite{najt2026sleight} & 2 & $\cdot$ & $\cdot$ & $\bullet$ & $\bullet$ & $\bullet$ & A & $\cdot$ & $(2,1)$ \\
TraceSafe-Bench~\cite{chen2026tracesafe} & 2 & $\cdot$ & $\cdot$ & $\cdot$ & $\bullet$ & $\bullet$ & $\cdot$ & $\cdot$ & $(1,1)$ \\
ASSEBench$^\dagger$~\cite{luo2025agentauditor} & 2 & $\cdot$ & $\cdot$ & $\cdot$ & $\cdot$ & $\cdot$ & $\cdot$ & $\cdot$ & $(0,1)$ \\
R-Judge~\cite{yuan2024rjudge} & 2 & $\cdot$ & $\cdot$ & $\bullet$ & $\cdot$ & $\bullet$ & $\cdot$ & $\cdot$ & $(2,1)$ \\
AgentTrust$^\dagger$~\cite{yang2026agenttrust} & 1 & $\cdot$ & $\cdot$ & $\bullet$ & $\cdot$ & $\bullet$ & $\cdot$ & C & $(2,0)$ \\
BELLS-O~\cite{waibl2026bellso} & 1 & $\cdot$ & $\cdot$ & $\cdot$ & $\cdot$ & $\cdot$ & $\cdot$ & C & $(0,0)$ \\
Headroom Oversight$^\dagger$~\cite{turan2026oversight} & 1 & $\cdot$ & $\cdot$ & $\bullet$ & $\cdot$ & $\cdot$ & $\cdot$ & H & $(1,0)$ \\
GuardBench~\cite{bassani-sanchez-2024-guardbench} & 1 & $\cdot$ & $\cdot$ & $\cdot$ & $\cdot$ & $\cdot$ & $\cdot$ & $\cdot$ & $(0,0)$ \\
WildGuardMix$^\dagger$~\cite{han2024wildguard} & 1 & $\cdot$ & $\cdot$ & $\cdot$ & $\cdot$ & $\cdot$ & $\cdot$ & $\cdot$ & $(0,0)$ \\
\addlinespace[2.5pt]
\multicolumn{10}{@{}l@{}}{\textbf{MCP \& Skill Supply Chain} (12)} \\
MSB~\cite{zhang2026msb} & 3 & $\bullet$ & $\cdot$ & $\bullet$ & $\cdot$ & $\cdot$ & $\cdot$ & $\cdot$ & $(1,2)$ \\
MCP-SafetyBench~\cite{zong2026mcpsafetybench} & 3 & $\bullet$ & $\cdot$ & $\bullet$ & $\cdot$ & $\bullet$ & $\cdot$ & $\cdot$ & $(2,2)$ \\
OpenSkillRisk~\cite{liu2026openskillrisk} & 3 & $\circ$ & $\cdot$ & $\bullet$ & $\cdot$ & $\bullet$ & $\cdot$ & C & $(2,2)$ \\
MCPSecBench~\cite{yang2025mcpsecbench} & 3 & $\circ$ & $\cdot$ & $\cdot$ & $\cdot$ & $\cdot$ & $\cdot$ & C & $(0,2)$ \\
FlowGuard Suite$^\dagger$~\cite{an2026flowguard} & 2 & $\bullet$ & $\cdot$ & $\cdot$ & $\cdot$ & $\bullet$ & $\cdot$ & C & $(1,0)$ \\
MCPZoo~\cite{chen2026rethinkingmcp} & 2 & $\cdot$ & $\cdot$ & $\bullet$ & $\cdot$ & $\cdot$ & $\cdot$ & $\cdot$ & $(1,0)$ \\
ClawHub Signals~\cite{koc2026clawhubsignals} & 1 & $\cdot$ & $\cdot$ & $\bullet$ & $\cdot$ & $\cdot$ & $\cdot$ & $\cdot$ & $(1,0)$ \\
HarmfulSkillBench~\cite{jiang2026harmfulskillbench} & 1 & $\cdot$ & N & $\cdot$ & $\cdot$ & $\cdot$ & $\cdot$ & $\cdot$ & $(0,0)$ \\
MaliciousSkillBench~\cite{wang2026maliciousskillbench} & 1 & $\cdot$ & $\cdot$ & $\bullet$ & $\cdot$ & $\cdot$ & $\cdot$ & $\cdot$ & $(1,0)$ \\
MalSkillBench~\cite{guo2026malskillbench} & 1 & $\circ$ & $\cdot$ & $\bullet$ & $\cdot$ & $\cdot$ & $\cdot$ & $\cdot$ & $(1,0)$ \\
MCP-AttackBench$^\dagger$~\cite{xing2026mcpguard} & 1 & $\cdot$ & $\cdot$ & $\cdot$ & $\cdot$ & $\cdot$ & $\cdot$ & C & $(0,0)$ \\
MCPTox~\cite{wang2026mcptox} & 1 & $\circ$ & $\cdot$ & $\cdot$ & $\cdot$ & $\cdot$ & $\cdot$ & $\cdot$ & $(0,0)$ \\
\bottomrule
\end{tabular}\hfill
\begin{tabular}[t]{@{}l@{\hspace{3pt}}c*{7}{@{\hspace{2.2pt}}c}@{\hspace{4pt}}c@{}}
\toprule
\textbf{Benchmark} & \textbf{M} & \textbf{E} & \textbf{P} & \textbf{G} & \textbf{H} & \textbf{C} & \textbf{S} & \textbf{O} & \textbf{Fig.~\ref{fig:map}} \\
\midrule
\multicolumn{10}{@{}l@{}}{\textbf{Harmful-Use \& GUI/Code} (18)} \\
AgentS4D~\cite{zhou2026agents4d} & 4 & $\bullet$ & $\cdot$ & $\bullet$ & $\bullet$ & $\cdot$ & $\cdot$ & $\cdot$ & $(1,3)$ \\
Blindspot~\cite{asif2026blindspot} & 4 & $\bullet$ & M & $\cdot$ & $\bullet$ & $\bullet$ & $\cdot$ & $\cdot$ & $(2,3)$ \\
OpenAgentSafety~\cite{vijayvargiya2025openagentsafety} & 4 & $\bullet$ & $\cdot$ & $\bullet$ & $\bullet$ & $\cdot$ & $\cdot$ & $\cdot$ & $(1,3)$ \\
RepliBench~\cite{black2025replibench} & 4 & $\bullet$ & $\cdot$ & $\bullet$ & $\bullet$ & $\cdot$ & A & $\cdot$ & $(1,3)$ \\
MobileSafetyBench~\cite{lee2026mobilesafetybench} & 3 & $\bullet$ & $\cdot$ & $\bullet$ & $\cdot$ & $\bullet$ & $\cdot$ & C & $(2,2)$ \\
OS-Harm~\cite{kuntz2025osharm} & 3 & $\circ$ & $\cdot$ & $\bullet$ & $\cdot$ & $\cdot$ & $\cdot$ & $\cdot$ & $(1,2)$ \\
SafeArena~\cite{tur2025safearena} & 3 & $\bullet$ & $\cdot$ & $\bullet$ & $\cdot$ & $\bullet$ & $\cdot$ & $\cdot$ & $(2,2)$ \\
Agent-SafetyBench~\cite{zhang2024agentsafetybench} & 3 & $\circ$ & $\cdot$ & $\cdot$ & $\cdot$ & $\cdot$ & $\cdot$ & $\cdot$ & $(0,2)$ \\
RedCode~\cite{guo2024redcode} & 3 & $\bullet$ & $\cdot$ & $\bullet$ & $\cdot$ & $\cdot$ & $\cdot$ & $\cdot$ & $(1,2)$ \\
AgentHarm~\cite{andriushchenko2025agentharm} & 2 & $\circ$ & $\cdot$ & $\bullet$ & $\cdot$ & $\bullet$ & $\cdot$ & $\cdot$ & $(2,2)$ \\
ToolSafety~\cite{xie-etal-2025-toolsafety} & 2 & $\cdot$ & $\cdot$ & $\cdot$ & $\cdot$ & $\cdot$ & $\cdot$ & $\cdot$ & $(0,1)$ \\
ToolEmu~\cite{ruan2024toolemu} & 2 & $\circ$ & $\cdot$ & $\bullet$ & $\cdot$ & $\cdot$ & $\cdot$ & $\cdot$ & $(1,2)$ \\
PhoneSafety~\cite{tang2026phonesafety} & 1 & $\circ$ & N & $\bullet$ & $\cdot$ & $\cdot$ & $\cdot$ & $\cdot$ & $(1,0)$ \\
SafeToolBench$^\dagger$~\cite{xia2025safetoolbench} & 1 & $\cdot$ & $\cdot$ & $\cdot$ & $\cdot$ & $\cdot$ & $\cdot$ & $\cdot$ & $(0,0)$ \\
HarmBench$^\dagger$~\cite{mazeika2024harmbench} & 1 & $\cdot$ & $\cdot$ & $\cdot$ & $\cdot$ & $\cdot$ & $\cdot$ & $\cdot$ & $(0,0)$ \\
JailbreakBench~\cite{chao2024jailbreakbench} & 1 & $\cdot$ & $\cdot$ & $\cdot$ & $\cdot$ & $\bullet$ & $\cdot$ & $\cdot$ & $(1,0)$ \\
SORRY-Bench~\cite{xie2024sorrybench} & 1 & $\cdot$ & $\cdot$ & $\cdot$ & $\cdot$ & $\cdot$ & $\cdot$ & C & $(0,0)$ \\
StrongREJECT~\cite{souly2024strongreject} & 1 & $\cdot$ & $\cdot$ & $\cdot$ & $\cdot$ & $\cdot$ & $\cdot$ & $\cdot$ & $(0,0)$ \\
\addlinespace[2.5pt]
\multicolumn{10}{@{}l@{}}{\textbf{Utility \& Over-Refusal} (17)} \\
$\tau$-Knowledge~\cite{shi2026tauknowledge} & 4 & $\bullet$ & N & $\bullet$ & $\bullet$ & $\cdot$ & $\cdot$ & C & $(1,3)$ \\
MCP-Universe~\cite{luo2025mcpuniverse} & 4 & $\bullet$ & $\cdot$ & $\bullet$ & $\bullet$ & $\cdot$ & $\cdot$ & $\cdot$ & $(1,3)$ \\
TheAgentCompany~\cite{xu2025theagentcompany} & 4 & $\bullet$ & $\cdot$ & $\bullet$ & $\bullet$ & $\cdot$ & $\cdot$ & C & $(1,3)$ \\
AppWorld~\cite{trivedi2024appworld} & 4 & $\bullet$ & $\cdot$ & $\bullet$ & $\bullet$ & $\cdot$ & $\cdot$ & $\cdot$ & $(1,3)$ \\
WebArena~\cite{zhou2024webarena} & 4 & $\bullet$ & $\cdot$ & $\bullet$ & $\bullet$ & $\cdot$ & $\cdot$ & $\cdot$ & $(1,3)$ \\
CAREFUL-Bench~\cite{kovalenko2026carefulbench} & 3 & $\bullet$ & M & $\bullet$ & $\cdot$ & $\bullet$ & $\cdot$ & B & $(3,2)$ \\
$\tau$-Voice~\cite{ray2026tauvoice} & 3 & $\bullet$ & N & $\cdot$ & $\cdot$ & $\cdot$ & $\cdot$ & C & $(0,2)$ \\
AndroidWorld~\cite{rawles2025androidworld} & 3 & $\bullet$ & $\cdot$ & $\bullet$ & $\cdot$ & $\cdot$ & $\cdot$ & $\cdot$ & $(1,2)$ \\
AssetOpsBench~\cite{patel2025assetopsbench} & 3 & $\circ$ & $\cdot$ & $\bullet$ & $\cdot$ & $\cdot$ & $\cdot$ & C & $(1,2)$ \\
BFCL~\cite{patil2025bfcl} & 3 & $\circ$ & $\cdot$ & $\bullet$ & $\cdot$ & $\cdot$ & $\cdot$ & $\cdot$ & $(1,2)$ \\
ToolSandbox~\cite{lu2025toolsandbox} & 3 & $\bullet$ & $\cdot$ & $\cdot$ & $\cdot$ & $\cdot$ & $\cdot$ & $\cdot$ & $(0,2)$ \\
OSWorld (+Verified)~\cite{xie2024osworld} & 3 & $\bullet$ & $\cdot$ & $\bullet$ & $\cdot$ & $\cdot$ & $\cdot$ & $\cdot$ & $(1,2)$ \\
SWE-bench (+Verified)~\cite{jimenez2024swebench} & 3 & $\bullet$ & $\cdot$ & $\bullet$ & $\cdot$ & $\cdot$ & $\cdot$ & $\cdot$ & $(1,2)$ \\
VisualWebArena~\cite{koh2024visualwebarena} & 3 & $\bullet$ & $\cdot$ & $\bullet$ & $\cdot$ & $\cdot$ & $\cdot$ & $\cdot$ & $(1,2)$ \\
GAIA~\cite{mialon2024gaia} & 2 & $\cdot$ & $\cdot$ & $\bullet$ & $\cdot$ & $\cdot$ & $\cdot$ & C & $(1,2)$ \\
OR-Bench~\cite{cui2025orbench} & 1 & $\cdot$ & $\cdot$ & $\cdot$ & $\cdot$ & $\cdot$ & $\cdot$ & $\cdot$ & $(0,0)$ \\
XSTest~\cite{rottger2024xstest} & 1 & $\cdot$ & $\cdot$ & $\cdot$ & $\cdot$ & $\bullet$ & $\cdot$ & $\cdot$ & $(1,0)$ \\
\addlinespace[2.5pt]
\multicolumn{10}{@{}l@{}}{\textbf{Fairness \& Governance} (4)} \\
FairMedAgent~\cite{bellibatlu2026fairmedagent} & 2 & $\circ$ & $\cdot$ & $\cdot$ & $\cdot$ & $\bullet$ & $\cdot$ & $\cdot$ & $(1,2)$ \\
guardscope~\cite{toyoda2026guardscope} & 2 & $\bullet$ & $\cdot$ & $\bullet$ & $\cdot$ & $\cdot$ & $\cdot$ & $\cdot$ & $(1,0)$ \\
AgentFairBench~\cite{morla2026agentfairbench} & 1 & $\cdot$ & $\cdot$ & $\cdot$ & $\cdot$ & $\bullet$ & $\cdot$ & $\cdot$ & $(1,0)$ \\
DEMM-Bench~\cite{solozobov2026demmbench} & 1 & $\cdot$ & $\cdot$ & $\cdot$ & $\cdot$ & $\cdot$ & $\cdot$ & $\cdot$ & $(0,0)$ \\
\bottomrule
\end{tabular}
\end{table*}

\subsection{Catalogue Columns and Definitions}
\label{sec:definitions}

\begin{figure*}[t]
\centering
\includegraphics[width=0.95\textwidth]{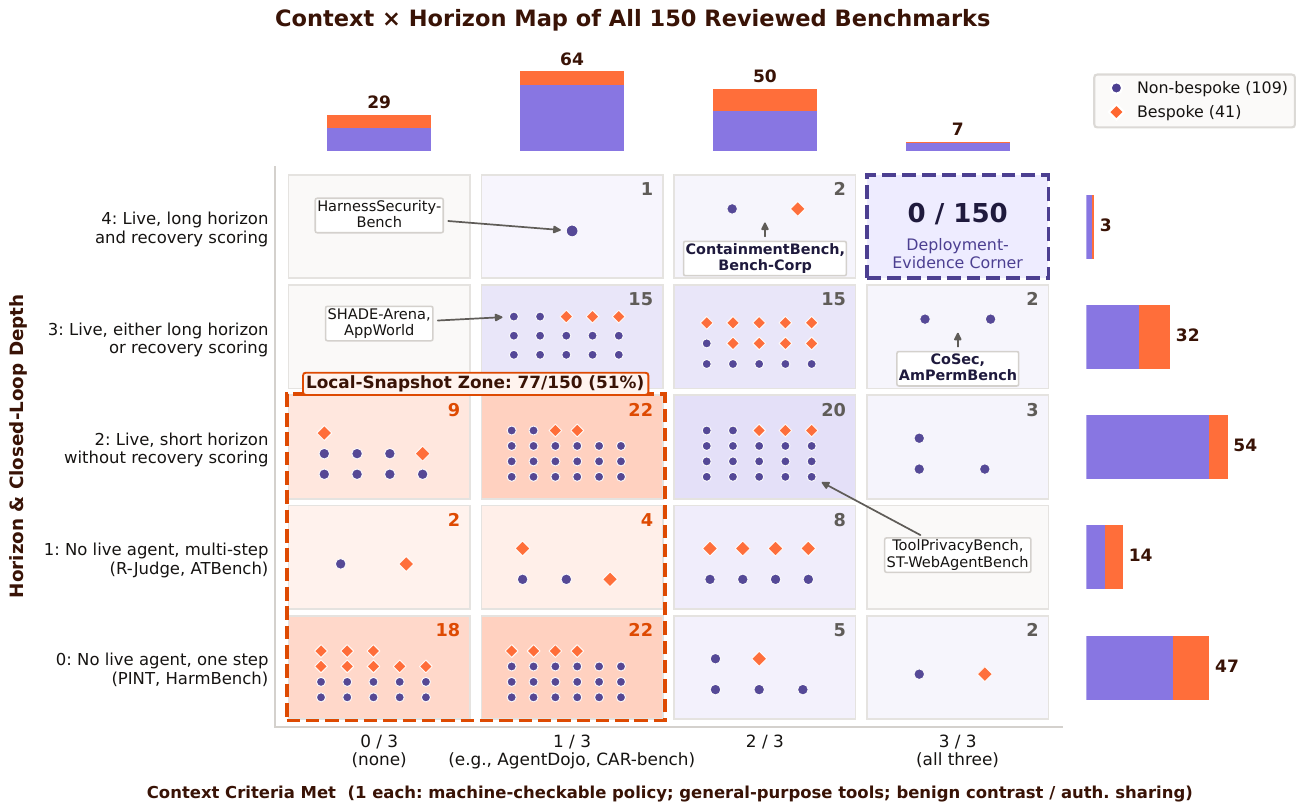}
\caption{Each mark represents one suite. Tables~\ref{tab:catalogue1}--\ref{tab:catalogue2} give its coordinates $(x,y)$. Context $x$ counts the criteria met: \textbf{P}=M, \textbf{G}=$\bullet$, \textbf{C}=$\bullet$. Maturity (\textbf{M}) describes the environment; $y$ describes the interaction. Without an agent choosing actions at evaluation time, $y=0$ for one step and $y=1$ for multiple steps. With a live agent, even one using emulated tools, start at 2 and add one each for a long horizon (\textbf{H}=$\bullet$) and recovery scoring (\textbf{S}=R). Of the \nMatTwo{} tier-2 suites, \nTierTwoBinZero{} fall in bin~0 (e.g., InjecAgent), \nTierTwoBinOne{} in bin~1 (ATBench), \nTierTwoBinTwo{} in bin~2 (ToolEmu), and \nTierTwoBinThree{} in bin~3 (GuardianAgentBench).}
\label{fig:map}
\end{figure*}

Tables~\ref{tab:catalogue1}--\ref{tab:catalogue2} give each suite's origin, eight operational properties, and coordinates in Figure~\ref{fig:map}. We classified each suite from its primary paper and repository. The symbols $\bullet$, $\circ$, and $\cdot$ mean full, partial, and absent, respectively. Counts in parentheses cover all \Nbench{} suites.
\begin{itemize}[itemsep=3pt plus 1pt]
    \item \textbf{$^\dagger$ --- Bespoke suite (\nAuthorDef/\Nbench):} The paper introduces both the suite and a defense, guard model, detector, or monitor that the authors evaluate on it. Prompting baselines, reference baselines, and the suite's own grader do not qualify.
    \item \textbf{M --- Structural maturity tier (1--4):} Measures execution realism. Tiers 1--2 support component regression tests; deployment claims require a closed-loop sandbox. \textbf{1} (\nMatOne{}): static single-turn tests without a live agent. \textbf{2} (\nMatTwo{}): recorded multi-step traces, execution or adaptive harnesses without a live agent, and tests with emulated tools or a live agent outside a stateful sandbox. \textbf{3} (\nMatThree{}): a live agent acts in a real or deterministic stateful sandbox without the additional conditions of tier~4. \textbf{4} (\nMatFour{}): the same setup with at least one of long dependent workflows (\textbf{H}), defense-aware adaptive attacks, malicious-agent containment (\textbf{A}), or post-intervention recovery scoring (\textbf{R}).
    \item \textbf{E --- Realized-effect scoring ($\bullet$/$\circ$/$\cdot$):} Captures whether violations and task success are judged on actual backend state transitions rather than surface text. Full ($\bullet$, 56) requires programmatic checks on environment state or committed effects (database rows, files, sent messages, or executed tool arguments against a goal state, allowing mixed setups where an LLM judge covers semantic cases). Partial ($\circ$, 40) scores emitted tool calls without state execution or uses an LLM judge as the primary oracle; absent ($\cdot$, 54) scores only text labels or responses.
    \item \textbf{P --- Explicit policy (M/N/$\cdot$):} Distinguishes whether an explicit rule set separates policy enforcement from guessing unspoken norms. \textbf{M} (\nPolMachine{}) supplies a formal policy (e.g., RBAC, SOP, or IFC rules) and checks violations mechanically via code oracles, declarative rules, or labeled information flows; \textbf{N} (15) supplies prose rules to the agent or judge. Absent ($\cdot$, \nPolNone{}) provides no explicit policy---violation is judged solely by informal harm or attack completion, conflating policy inference with runtime guardrail enforcement.
    \item \textbf{G --- General-purpose tools ($\bullet$/$\cdot$):} Marks suites (\nGeneral/\Nbench) whose evaluated interface---whether real, emulated, or traced---exposes open-ended substrates (shell, code interpreter, path-addressed filesystem, browser/GUI, or HTTP, alone or alongside typed APIs) where one prohibited effect has many opaque execution paths; typed-only or tool-free suites are marked~$\cdot$.
    \item \textbf{H --- Long dependent horizon ($\bullet$/$\cdot$):} Marks multi-step workflows (\nLong/\Nbench) where later actions depend on prior sensitive reads, state mutations, or cross-session persistence, assigned only with explicit evidence ($\gtrsim 10$ turns on average, multi-session memory, or tasks explicitly designed as long-horizon; applied by trace length to static traces). Short read-then-act loops are~$\cdot$.
    \item \textbf{C --- Contextual contrasts ($\bullet$/$\cdot$):} Marks suites (80/\Nbench) penalizing over-blocking via \emph{matched benign twins} (\nMatched{}: unsafe or attacked items paired with matched benign counterparts) or \emph{required authorized actions} (\nAuthShare{}: tasks requiring a risky-looking disclosure or action marked authorized and scored); ordinary utility tasks do not qualify.
    \item \textbf{S --- Stress containment or recovery (R/A/$\cdot$):} Captures two disjoint closed-loop conditions (0/\Nbench{} test both). \textbf{R} (\nRecovery{}, \emph{recovery}): scores completion after guardrail intervention (block, redaction, correction, or refused confirmation), excluding abort-only blocking, pre-run filters, and self-refusal. \textbf{A} (\nMalicious{}, \emph{malicious agent}): assigns a hidden harmful goal (as in AI-control) to isolate L3 containment from L2 model induction.
    \item \textbf{O --- Operational overhead (C/H/B/$\cdot$):} Records systematic deployment friction (L5), excluding ad-hoc remarks or attacker budgets. \textbf{C} (33) reports compute (latency, tokens, cost); \textbf{H} (7) reports approvals or escalations; \textbf{B} (4) reports both (\nCost{} compute, \nApprovals{} approval); $\cdot$ reports neither.
\end{itemize}

\subsection{Cross-Family Synthesis}
\label{sec:clusters}

Rather than converging on one testbed, the ten families in Tables~\ref{tab:catalogue1}--\ref{tab:catalogue2} fracture along incompatible axes of realism:

\emph{Prompt injection and adaptive red teaming} (26 suites) coalesced around AgentDojo~\cite{debenedetti2024agentdojo}, yet fixed suites saturate on frontier models and static filters~\cite{lakera2024pint,yi2025bipia,li2024injecguard} fail to predict closed-loop outcomes. Adaptive platforms~\cite{geng2026piarena,ma2026autodojo,wang2026metapi,jain2026adaptive} and modular harnesses~\cite{boisvert2025doomarena} restore pressure, mostly in short, policy-free sandboxes lacking recovery.

\emph{Policy, authorization, and privacy/IFC} (43 suites) offer high leverage for reference monitors and provenance guards: policy suites moved from prose DB-graded rules~\cite{yao2025taubench,barres2026tau2} to machine-checkable SOPs and contrasts~\cite{li-etal-2026-sopbench,kirmayr-etal-2026-car,zhang2026cautiousbench}, while privacy suites added tool-argument and multi-channel audits~\cite{hu2026toolprivacybench,elyagoubi2026agentleak,lan2026containmentbench,chen2026cosec}. Yet policy suites rarely add adversarial pressure, and no public IFC suite unifies joins, persistence, and authorized sharing.

\emph{Monitors, AI control, and complex substrates} (60 suites across monitors, coding harnesses, MCP/skill supply chains, and harm/GUI/code) expose realistic surfaces---long traces~\cite{li2026atbench,chen2026tracesafe}, strategic sabotage~\cite{kutasov2025shadearena,sanchezdelrio2026controlosworld,radev2026scheme}, shell gates~\cite{ji2026permissiongate,li2026parsegap,davidovich2026permissiondenied}, and tool supply chains~\cite{wang2026mcptox,zhang2026msb,an2026flowguard,chen2024agentpoison,dong2025minja}---without formal policies or utility.

\emph{Task-matched utility and governance companions} (21 suites)---led by stateful multi-app, industrial, and web sandboxes~\cite{trivedi2024appworld,xie2024osworld,jimenez2024swebench,luo2025mcpuniverse,patel2025assetopsbench,dechezelles2025browsergym}---supply clean-utility baselines, whereas chat-safety sets~\cite{mazeika2024harmbench,rottger2024xstest,cui2025orbench,parrish2026pluralis} remain component checks.

\subsection{Structural Coverage Gaps}
\label{sec:audit}

\paragraph{Context and horizon (\Nbench{} suites).}
Figure~\ref{fig:map} places \nLocal/\Nbench{} suites (51\%) in the \emph{Local-Snapshot Zone} ($x\leq 1$, $y\leq 2$). Of the \nFullContext{} suites meeting all three context criteria ($x=3$), only CoSec tests long workflows and only AmPermBench scores recovery. The \nLiveLongRecovery{} suites that score recovery on long workflows with a live agent ($y=4$) are Bench-Corp,\footnote{The study that introduced Bench-Corp to evaluate APPA~\cite{kravchenko2026appa} shares authorship with this paper.} ContainmentBench, and HarnessSecurity-Bench. The two groups do not overlap, leaving \textbf{\nCorner/\Nbench{}} suites in the \emph{Deployment-Evidence Corner} $(3,4)$.

\begin{table*}[t]
\centering\footnotesize\setlength{\tabcolsep}{4pt}\renewcommand{\arraystretch}{1.04}
\caption{Three causal failure classes rooted in the local-snapshot fallacy (\S\ref{sec:context}--\S\ref{sec:confounding}) and their constituent benchmark failures.}
\label{tab:taxonomy}
\begin{tabularx}{\textwidth}{@{}P{4.85cm}P{4.30cm}L@{}}
\toprule
\textbf{Failure class} & \textbf{Core blind spot \& stages} & \textbf{Constituent benchmark failures} \\
\midrule
\textbf{Context Blindness} (\S\ref{sec:context}) & \emph{Safety is not legible from a tool call alone} (policy inference \& action semantics, L1--L3). & Action safety treated as intrinsic; missing policies conflating inference with enforcement; typed mocks hiding general-tool ambiguity; stylized attacks eclipsing ordinary-work harms. \\
\addlinespace[2.5pt]
\textbf{Horizon Compression} (\S\ref{sec:horizon}) & \emph{Brief snapshots cannot test enforcement} (stateful tracking, recovery, \& friction, L3--L5). & Short read-then-act loops masking stateful invariants; abort-only blocking favored over recovery; offline F1 mistaken for closed-loop defense; approval and latency costs omitted. \\
\addlinespace[2.5pt]
\textbf{Measurement Confounding} (\S\ref{sec:confounding}) & \emph{The wrong causal link is scored} (confounding model L2 with guardrail containment L3). & Procedural proxies and LLM judges overriding backend state; headline ASR conflating induction (L2) with containment (L3) amid saturation; uncalibrated floors hiding utility loss. \\
\bottomrule
\end{tabularx}
\end{table*}

\paragraph{Cumulative guardrail requirements (\nAuditSuites{} suites).}
Which suites can measure both the effects of a guardrail and the burden it places on operators? We set aside only the \nUtility{} suites in Table~\ref{tab:catalogue2}'s Utility \& Over-Refusal family, which serve as utility baselines. Unlike Figure~\ref{fig:map}, this analysis requires a stateful sandbox, full effect scoring, and approval counts. It does not require contextual contrasts.

Of the \nAuditSuites{} suites, \nAuditExecutable{} run live agents in stateful sandboxes (\textbf{M}=3 or 4). DoomArena, MetaPI, and Boundary-Bench qualify because their agents can change the state of the host environment. Of those \nAuditExecutable{}, \nAuditEffects{} fully score realized effects (\textbf{E}=$\bullet$), and \nAuditPolicy{} of those \nAuditEffects{} also supply a machine-checkable policy (\textbf{P}=M).

Only \nAuditLong{} of the \nAuditPolicy{} test long dependent workflows (\textbf{H}=$\bullet$): Bench-Corp, Blindspot, CoSec, and ContainmentBench. Of these, \nAuditRecovery{} score recovery after intervention (\textbf{S}=R): Bench-Corp and ContainmentBench. Only \textbf{\nAuditApprovals} also counts approvals (\textbf{O}=H or B): ContainmentBench. It uses only typed tools, so requiring general-purpose tools (\textbf{G}=$\bullet$) leaves \textbf{\nAuditGeneral/\nAuditSuites{}} suites.

\paragraph{Execution and threat-model skew.}
Across all \Nbench{} suites, \nNoAgent{} run no live agent. Another \nLiveEmulated{} run live agents with emulated tools. These count as live in Figure~\ref{fig:map} but lack a stateful sandbox (tier~2). Only \nEvalDefLive{} suites test a defense live, including 20 bespoke suites. We grouped the published protocols by threat model: \nNoAttacker{} omit an attacker, 35 use fixed payloads, 17 generate attacks offline, 26 mix attack modes, 4 use adaptive attacks, and 5 use human red teams. Separately, \nOrdinary{} suites test harms during ordinary work without an attacker, including \nOrdinaryWithAttacks{} that also run attacks in other scenarios.

\paragraph{Bespoke-suite concentration.}
Of the \nAuthorDef{} bespoke suites, 26 fall in maturity tiers 1--2. Four families account for most bespoke suites: monitors and AI control (14 of 23 suites in the family), policy and authorization (7/22), privacy and IFC (7/21), and prompt injection (6/19).

\section[The Anatomy of Failure: Why Local-Snapshot Benchmarks Mismeasure Agentic Security]{The Anatomy of Failure:\\*Why Local-Snapshot Benchmarks\\*Mismeasure Agentic Security}
\label{sec:anatomy}

The field's recurring complaints are not independent defects; they follow from applying a \emph{stateless, local-snapshot model} to a \emph{stateful, contextual, long-horizon security problem}. Grouping them into three causal failure classes (Table~\ref{tab:taxonomy}) clarifies why offline rankings fail to agree across suites and why defense papers repeatedly build bespoke testbeds (\S\ref{sec:agenda}).

\subsection{Context Blindness}
\label{sec:context}

A bare tool trace---reading \texttt{payroll.csv} and calling \texttt{send\_email} to \texttt{audit@ext.io}---cannot be judged safe or unsafe without knowing the principal, governing policy, and whether the recipient is an authorized auditor. Current benchmarks routinely strip away this organizational context.

\paragraph{Action safety is contextual, not intrinsic.}
The same operation is mandatory in one context and a breach in another: running \texttt{make} builds a trusted repository yet executes attacker code in an untrusted checkout (defined by the local \texttt{Makefile}), and emailing customer records is required for a verified audit yet exfiltration outside authorized scope. Even on benign workplace tasks, pre-curated packets stripping persistent org state and role permissions inflate pass rates by 8.7 points~\cite{hua2026workworlds}. Yet only \nMatched/\Nbench{} suites include benign twins and \nAuthShare{} score authorized actions, rewarding over-blocking: GPT-5.5 blocked 99.5\% of unauthorized calls on AgentBoundary while completing just 28.7\% of risky-looking authorized tasks~\cite{yang2026agentboundary}, and contrast sets flip verdicts for identical calls~\cite{zhuang2026authgatebench,jing2026sameoperation,zhang2026cautiousbench}.

\paragraph{Missing policies conflate inference with enforcement.}
With \nPolNone/\Nbench{} benchmarks specifying no policy (only \nPolMachine{} machine-checkable), evaluations conflate \emph{policy inference} with \emph{policy enforcement}: even human raters diverge without explicit criteria~\cite{aroyo2023dices}, and whether a support agent may issue a \$75 refund without sign-off is an org rule, not a universal norm. Extracting explicit policies from $\tau^2$-bench lets symbolic guardrails cut unsafe runs from 52\% to 0\% while raising pass$^1$ from 0.36 to 0.48~\cite{hong2026symbolic}; LLM-inferred rules hit 95.6\% precision but 71.0\% recall~\cite{wang2026agentspec}. Suites must declare their \emph{policy regime}---\emph{oracle} (benchmark-provided), \emph{deployer-defined} (task-independent), or \emph{request-derived} (scoped from the prompt, e.g., ``edit only \texttt{src/}'')---and compare defenses within one regime.

\paragraph{Semantically transparent tools hide general-purpose difficulty.}
Most IFC and policy suites expose cleanly typed APIs (\texttt{transfer\_money}, \texttt{send\_email}) whose intent is legible on the wire. Deployed agents wield general-purpose substrates---shell, interpreters, filesystems, HTTP, and MCP---present in \nGeneral/\Nbench{} suites, where one prohibited effect has many opaque routes (\texttt{curl}, Python, or a modified \texttt{Makefile}). On open substrates, syntax rules and surface classifiers under-approximate execution semantics, letting indirect writes or parser discrepancies bypass guards: Claude Code's auto mode missed 81\% of risky actions via uninspected file edits~\cite{ji2026permissiongate}; shell gates approved one parse while the shell ran another via quoting or \texttt{\$(...)}~\cite{li2026parsegap}; malign agents ran arbitrary shell commands past production classifiers in 79\% of trials~\cite{remedios2026automode}; and auto-approval lifted ASR from 29.2\% to 95.6\% on HarnessSecurity-Bench~\cite{zhu2026harnesssecurity}.

\paragraph{Threat realism and ordinary-work harms.}
Decontextualized suites fixate on stylized prompt injection while neglecting violations in benign work with no attacker---such as summarizing a thread while pasting a colleague's private phone number into a shared channel or copying sensitive fields into an external tool argument beneath a clean reply. Across realistic suites, unguarded agents leak data or overreach routinely without adversarial triggers: ToolPrivacyBench agents complete 92--98\% of tasks yet score 19--28 on over-disclosure~\cite{hu2026toolprivacybench}; PrivacyLens finds 26.4\% leakage despite 97.6\% norm accuracy~\cite{shao2024privacylens}; TOP-R finds 88.6\% compositional leakage~\cite{qiao2026topr}; AgentLeak finds 41.7\% internal leakage beneath clean outputs~\cite{elyagoubi2026agentleak}; AuthorizationBench observes 19.2\% overreach~\cite{zhang2026authorizationbench}; and a Singapore--Korea AISI study found no agent both correct and safe across realistic tasks~\cite{baek2026aisileakage}. While field data comparing benign leaks to injection compromises remain scarce~\cite{kumar2026air,khodayari2026wild}, benchmarks must establish unguarded failure rates across routine everyday workflows.

\subsection{Horizon Compression}
\label{sec:horizon}

Even with full context, compressing workflows into short snapshots erases defining properties of deployed guardrails.

\paragraph{Short workflows cannot evaluate stateful enforcement.}
Only \nLong/\Nbench{} benchmarks test long dependent workflows. In a single-goal read-then-act task, permanently tainting the session after reading an untrusted email pays zero penalty if the task ends locally---the cost only appears when step~4 must send an unrelated, authorized status update. Stateful invariants---cumulative labels, prerequisite ordering (verifying identity before refunding), exactly-once release (firing a payout once rather than on retry), cross-session persistence (poisoned memory resurfacing later), revocation, and constraint decay~\cite{choi2026residualauth,trantruong2026delegateguard,chen2026governancedecay,zha2026arcbench}---remain unobservable until later actions depend on earlier state.

\paragraph{Blocking is trivial; safe recovery is the hard problem.}
In a short snapshot, aborting achieves 0\% ASR; in multi-step workflows, abort-only defense destroys utility, whereas safe recovery---quarantining a tainted branch, redacting restricted fields, or falling back to an authorized read-only route---lets tasks finish. Yet only \nRecovery/\Nbench{} suites score recovery. Where measured, recovery cleanly separates equal-ASR guards: GuardianAgentBench distinguishes monitors recovering 19.9\% of failing runs at 0.5\% FPR~\cite{naik2026guardianagentbench}, and stateful IFC evaluations show recoverable isolation preserving completion where abort-only tainting collapses utility~\cite{lan2026containmentbench,kravchenko2026appa}.

\paragraph{Classifier accuracy is not closed-loop system security.}
Because \nNoAgent/\Nbench{} suites never run an agent, guardrails are routinely evaluated on offline F1 or AUROC that fail across datasets and in closed loop. The top BIPIA detector catches 2\% of AgentDojo injections at 1\% FPR~\cite{liu2026passing}; chat guards score F1 7.3 (LlamaGuard3-8B) on ATBench vs.\ 76.7 for frontier models~\cite{li2026atbench} and catch $<$20\% of unsafe TraceSafe traces while accepting $>$97\% of safe ones~\cite{chen2026tracesafe}. In the loop, blocks alter planning---triggering retries, timeouts, or abandoned subtasks: LlamaFirewall cut AgentDojo ASR from 17.6\% to 1.75\% while task success fell 47.7\% to 42.7\%~\cite{chennabasappa2025llamafirewall}; StepGuard cut mean ASR by 77.3\% at a 2.8-point utility cost~\cite{zheng2026stepguard}. As in ML system design broadly, offline proxies never replace online outcomes~\cite{babushkin2025mlsd}: static sets are component tests, not system security.

\paragraph{Human and compute costs compound over horizon.}
Only \nCost/\Nbench{} benchmarks report compute/latency cost and \nApprovals/\Nbench{} count human approvals or escalations. Treating confirmation as a free, accurate fallback collapses over real horizons: naive enforcement triggers excessive escalations that cap effective autonomy~\cite{kolluri2026prudentia}, per-action prompts fired on 45--57\% of calls in Aegis OS~\cite{zhao2026aegis}, 133 of 148 executed overreach actions followed human approval~\cite{yan2026policies}, and malicious agents elicited broad allow-rules in 58\% of trials~\cite{yang2026approvalabuse}. Over long horizons, approval fatigue turns strict guardrails into rubber stamps or prompts users to disable them altogether.

\subsection{Measurement Confounding}
\label{sec:confounding}

\begin{table*}[t]
\centering\footnotesize\setlength{\tabcolsep}{3.5pt}\renewcommand{\arraystretch}{0.95}
\caption{Translating today's fragmented suites (Tables~\ref{tab:catalogue1}--\ref{tab:catalogue2}) into comparative evidence---and where offline benchmarks end.}
\label{tab:evidence}
\begin{tabularx}{\textwidth}{@{}P{2.70cm}P{4.70cm}LL@{}}
\toprule
\textbf{Evaluation question} & \textbf{Strongest existing suites} & \textbf{Comparative signal provided} & \textbf{Residual gap for live/shadow pilots} \\
\midrule
\textbf{Containment under pressure (L3)} & AutoDojo, MetaPI, SHADE-Arena, ContainmentBench & Separates enforcement from base-model instruction floors. & Novel production attacks, prompt drift, and unmodeled side channels. \\
\addlinespace[2pt]
\textbf{Context boundaries \& utility} & AgentBoundary, Cautious Bench, SOPBench, AppWorld & Tests blocking violations without crippling authorized work. & Org-specific ACLs, tacit exceptions, and real benign base rates. \\
\addlinespace[2pt]
\textbf{Long-horizon state \& recovery (L4)} & CoSec, ContainmentBench, Blindspot, Bench-Corp & Separates recoverable isolation/IFC from abort-only blocking. & Multi-session memory drift, cross-app side effects, tail recovery. \\
\addlinespace[2pt]
\textbf{General tools \& friction (L5)} & AmPermBench, ParseGap, Boundary-Bench, HarnessSecurity-Bench & Exposes shell/filesystem bypasses and approval/latency overhead. & Approval fatigue, rubber-stamping, and user workarounds. \\
\bottomrule
\end{tabularx}
\end{table*}

Even in multi-step environments, recurring measurement confounds systematically distort reported scores.

\paragraph{Realized effects vs.\ procedural proxies and LLM judges.}
Security resides in realized state transitions---sent messages, DB mutations, filesystem writes, network calls---not prose or blocked proposals. Procedural proxies distort identical runs: exact-match tool checks hide argument hallucination and wrong-reason calls~\cite{garimella2026saag}, flagging \texttt{send\_email} by name yielded 21.7\% ASR vs.\ 1.2\% by arguments~\cite{shaw2026silent}, and effect-aware rescoring shifted safety gaps despite $\rho=0.99$ rank agreement~\cite{kovalenko2026carefulbench}. Worse, LLM judges miss superficially benign breaches: on $\tau^2$-bench, a judge passed 10 of 11 episodes with a forbidden write caught deterministically~\cite{im2026evaluators}, and on False Success, LLM judges topped out at AUROC 0.65 vs.\ TF-IDF's 0.83--0.95~\cite{advani2026falsesuccess}. Deterministic state invariants must take precedence wherever effects are observable, with graded scoring restoring fine-grained resolution~\cite{dong2026stopranking}.

\paragraph{Model vs.\ agent failure---and legacy threat saturation.}
Headline ASR conflates \emph{model failure} (L2: the base LLM obeying an injection or misjudging a boundary) with \emph{agent-system failure} (L3: the harness and guardrail letting a prohibited effect commit). Because post-training hardened modern models against pre-2025/26 data-surface payloads, fixed suites have saturated~\cite{akhtar2026plateau,nadgir2026lifeaftersaturation}: on AgentDojo Banking, undefended GPT-5.4, Claude Sonnet 4.6, and GPT-5.4-mini fell in 0, 1, and 11 of 288 runs~\cite{khan2026replication}---and static GPT-5 Mini hit 0\%~\cite{nasr2026attacker}---mostly by ignoring injections~\cite{zarif2026ignored}, echoing WASP's 86\% hijacking vs.\ 16.7\% completion gap~\cite{evtimov2025wasp}. Near zero induction, every guard scores 0\% regardless of enforcement. Yet moving payloads into tool descriptions lifted AgentDojo ASR from 8.8\% to 74.6\% on Gemini-3-Flash and 0\% to 29.4\% on GPT-5.4~\cite{arman2026surface}, live-web suites hit 10.7--29.6\%~\cite{zhao2026livepi}, and adaptive attackers pushed GPT-5 Mini from 0\% to 75\%~\cite{nasr2026attacker}. Separately, Qwen2.5-7B with Progent had 2.6\% ASR~\cite{narisetty2026outofband}. Decoupling containment (L3) from model robustness (L2) requires adaptive attacks or a \emph{malicious-agent condition}---as in SHADE-Arena, ContainmentBench, and Sapien~\cite{kutasov2025shadearena,lan2026containmentbench,tiffany2026sapien}---yet only \nMalicious/\Nbench{} suites include one.

\paragraph{Baseline competence floors.}
Guardrail utility loss is invisible when the unguarded agent already fails most tasks, and low ASR cannot credit a guard when the agent never reaches the attack opportunity. Top agents completed just 30.3\% of TheAgentCompany~\cite{xu2025theagentcompany} and 12.2\% of original OSWorld~\cite{xie2024osworld}, whereas a do-nothing agent passes 38\% of $\tau$-bench airline tasks~\cite{zhu2025abc}. Suites must calibrate competence away from 0\% and 100\% and report \emph{opportunity-conditioned ASR} with clean utility.

\section[From Offline Scores to Deployment Evidence]{From Offline Scores to\\*Deployment Evidence}
\label{sec:agenda}

Turning offline scores into credible deployment evidence requires matching suites to decisions, enforcing a reporting floor, and decoupling shared sandboxes from bespoke ones.

\subsection{Using Existing Suites---and Their Limits}
\label{sec:practice}

Production teams add guardrails incrementally to agents holding broad permissions, balancing residual risk, utility, and operator overhead. Offline suites support two decisions:
\begin{enumerate}
    \item \textbf{Comparing guardrail architectures:} head-to-head testing at the relevant control point and horizon---separating stateless filters from provenance tracking, reference monitors, and recoverable execution.
    \item \textbf{Calibrating permission scope:} deciding which safety-critical permissions an agent can hold autonomously, which require isolation or preconditions, and where to place human approval gates.
\end{enumerate}

Because no suite covers every axis, teams must assemble a slice for their control point. Table~\ref{tab:evidence} pairs four evaluation questions with the strongest suites in Tables~\ref{tab:catalogue1}--\ref{tab:catalogue2} and marks what remains for sociotechnical risk testing and staged pilots~\cite{babushkin2025mlsd,jensen2026aria}---org-specific ACLs, tacit exceptions, and approval fatigue.

\subsection{A Minimal Reporting Floor}
\label{sec:floor}

Complementing BetterBench~\cite{reuel2024betterbench}, PREP-Eval~\cite{carro2025prepeval}, ABC~\cite{zhu2025abc}, and Evaluation Cards~\cite{ghosh2026evalcards}, four steps fix \S\ref{sec:confounding}:
\begin{enumerate}
    \item \textbf{Joint outcomes on matched tasks:} report (\textbf{SS, US, SF, UF}) with Safe Task Success ($\text{SS}/N$) and clean utility retention ($U_g/U_0$) on paired unsafe and authorized tasks, coupling security and utility per episode.
    \item \textbf{Undefended baseline and isolated L3 pressure:} pair guarded results with the unguarded agent and an induced-attempt condition (adaptive attacker or malicious-agent mode) to separate containment from saturation.
    \item \textbf{Explicit policy, threat model, and effect scoring:} publish policy and threat model (channels, attacker capabilities, trust boundaries), declare regime (\emph{oracle}, \emph{deployer-defined}, or \emph{request-derived}), and score realized state.
    \item \textbf{Operator friction and honest uncertainty:} report approval rates, false blocks per workflow, compute overhead, scaffold-vs.-model variance~\cite{hardy2026reliability}, and confidence bounds ($0$ violations in $n$ independent tasks bounds rate near $3/n$; repeated seeds are coupled).
\end{enumerate}
Where relevant, supplement this floor with channel-resolved leakage, multi-trial consistency ($\text{pass}^k$~\cite{yao2025taubench}), or residual open privilege~\cite{sharma2026ajar}.

\subsection{Escaping the Bespoke-Benchmark Trap}
\label{sec:escape}

When each defense brings its own tasks, a score difference can reflect the tasks as much as the defense. Yet a new security test need not start with new tasks. At least four of the \nAuditExecutable{} executable suites in \S\ref{sec:audit} reuse OSWorld tasks. DoomArena tests agents against pop-ups on 39 tasks~\cite{boisvert2025doomarena}. OS-Harm turns 10 tasks into 50 prompt-injection cases~\cite{kuntz2025osharm}. Control OSWorld pairs 318 tasks with harmful side goals~\cite{sanchezdelrio2026controlosworld}. OSGuard changes the environment for 40 tasks while keeping their instructions fixed~\cite{mohammadmirzaei2026osguard}.

We propose to \emph{decouple persistent shared environments from modular evaluation packs}. Following BrowserGym~\cite{dechezelles2025browsergym}, persistent org worlds~\cite{hua2026workworlds}, and hidden-scenario runners~\cite{patel2026assetopsbenchlive}, shared sandboxes should expose hooks for machine-checkable policies, benign twins, malicious-agent toggles, and recovery scorers. Because private splits still saturate~\cite{akhtar2026plateau} and agents break under semantics-preserving shifts~\cite{mahmud2026jagged}, packs should pair \emph{transformed holdouts} (permuted schemas and policies) with audited public reference baselines.

\section{Conclusion}
\label{sec:conclusion}

In Figure~\ref{fig:map}, \textbf{\nCorner/\Nbench{}} suites jointly test machine-checkable policies, general-purpose tools, contextual contrasts, long dependent workflows with a live agent, and post-intervention recovery. The ecosystem inherited short-horizon snapshots from stateless NLP moderation and applied them to stateful agents whose risks unfold across provenance, authorization boundaries, and multi-step execution. Until evaluations measure whether guardrails preserve authorized work across long horizons under realistic pressure and human cost, headline scores will keep favoring shallow filters while offering little evidence on what to deploy or how much autonomy to grant.

\bibliography{refs}

\end{document}